\documentclass[10pt,twocolumn,letterpaper]{article}
\usepackage[T1]{fontenc}     %
\usepackage{preprint}      %
\usepackage{booktabs,amsmath,amssymb}
\newcommand{\base}{unmodified model}
\makeatletter\let\tabinput\@@input\makeatother   %
\definecolor{linkblue}{rgb}{0.21,0.49,0.74}
\usepackage[pagebackref,breaklinks,colorlinks,allcolors=linkblue]{hyperref}
\usepackage{orcidlink}
\title{Natural-Image Stereograms for Feed-Forward 3D Models}
\author{Elias T.-H. Shieh\,\orcidlink{0009-0006-2120-8830}\\
University of Illinois Urbana-Champaign\\
{\tt\small tshieh2@illinois.edu}}
\begin{document}
\maketitle

\begin{abstract}
A feed-forward 3D model can estimate depth from two pictures, but its accuracy on ordinary scenes tells us little about how it responds when the pictures suggest a different shape from their disparity. We build natural-image stereograms by painting a photograph onto a hidden relief. The first view stays fixed as the relief changes, while the second view shifts according to the generated disparity. From images alone, seven models have median parallax gains between 0.01 and 0.16 across 200 test entries at the largest disparity setting. The range is unchanged on the 192 photographs left after removing repeats and exact matches to adapter training photographs. Classical matching and a trained stereo network give gains close to 1, the value for inverse depth proportional to the disparity. On the same stimuli, matches found from MASt3R's descriptors have a median horizontal error below half a pixel.

Low-rank adaptation on synthetic pairs, half of them stereograms, raises the gain to about 1 in MASt3R, DUSt3R and VGGT. When we exchange which right image is paired with each left image, using the same set of images, the adapted MASt3R's gain drops from 0.98 to nearly zero. On 83 real scenes with pictures of depth printed or displayed on flat surfaces, the MASt3R and DUSt3R adapters bring the large-error counts from 10 and 6 to zero under one scale alignment. With the scale set outside the pictures, the first runs bring those counts from 20 and 15 to 7 and 9. The effect depends on the camera side seen in training, and adaptation increases depth error for all three adapted models in a two-view test on Robust MVD's ETH3D split.
\end{abstract}

\section{Introduction}
Two photographs of a scene carry two kinds of evidence about its shape. Each picture alone suggests a shape, because roads recede and walls are flat. And points shift between the two pictures by an amount that depends on their distance.
Stereo matchers estimate depth by finding corresponding points across views. A single-image depth network estimates depth from one picture. Feed-forward 3D models such as DUSt3R \cite{wang2024dust3r}, MASt3R \cite{leroy2024mast3r}, VGGT \cite{wang2025vggt} and Depth Anything 3 \cite{lin2025da3} infer geometry directly from two input images.
In many ordinary scenes the two kinds of evidence agree, and an accuracy score leaves their contributions hard to distinguish. They disagree when a flat surface carries a picture of depth, and there these models have been reported to err like single-image models \cite{yao2025illusion}.
Posters, prints and screens are such surfaces, and a model that follows the picture there contradicts its own second view.

\begin{figure*}[t]
\centering
\includegraphics[width=\textwidth]{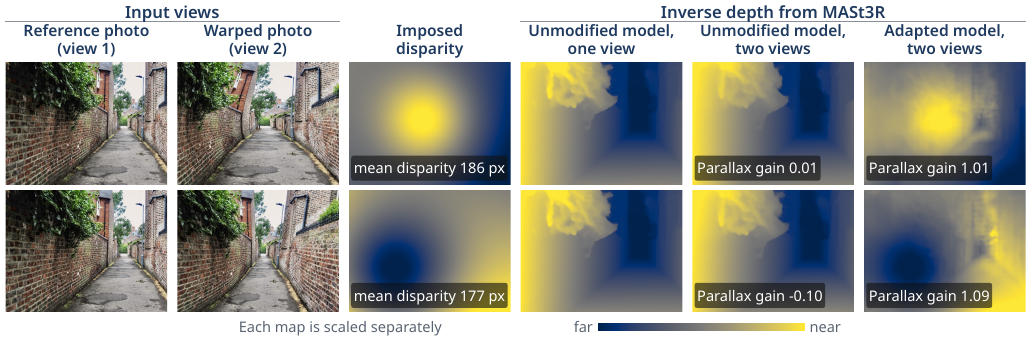}
\caption{\textbf{Natural-image stereograms keep the first view fixed while varying the relief.} Both rows use the same reference photograph and different hidden reliefs. View 2 shows the corresponding warp. The columns on the right compare the inverse depth predicted by MASt3R before and after adaptation. Each map has its own colour range.}
\label{fig:stimulus}
\end{figure*}

We ask how much a model's depth changes when the disparity changes and the reference photograph stays fixed. A \emph{natural-image stereogram} shows the same photograph painted onto a hidden relief (Fig.~\ref{fig:stimulus}, Sec.~\ref{sec:stimulus}). The relief sets the disparity of the second view. We measure how strongly this known disparity appears in the model's inverse depth by a regression coefficient, the \emph{parallax gain}: 1 if the inverse depth follows the disparity, 0 if it has no linear response.

At the largest disparity setting, the median gain ranges from 0.01 to 0.16 across the seven feed-forward models, while block matching gives a gain close to 1 (Sec.~\ref{sec:measure}). The information reaches the network: matches computed from MASt3R's descriptors are accurate on the same stimuli, even though its depth responds weakly to that disparity.

To test how readily this response can change, we train a small adapter. A rank-8 adapter trained for 5{,}000 steps on synthetic pairs, half of them stereograms, from 100 image entries raises MASt3R's gain from 0.11 to between 1.00 and 1.03 in three training runs and DUSt3R's from 0.16 to 1.00 and 1.05 (Sec.~\ref{sec:repair}). A control trained on pairs in which picture and parallax agree lowers the gain. The gain also depends on which side the second camera is on during training (Sec.~\ref{sec:side}).
The same change shows on real scenes in which a flat surface shows a picture of depth. We use the real-scene dataset of Yao et al.\ \cite{yao2025illusion}. Of the 83 scenes in our download, the \base{} fails badly in 10. None fail with the main adapter in any of its three training runs, while 14 and 13 fail in the two control runs (Sec.~\ref{sec:illusion}). With a stricter scale alignment, the count drops from 20 to 7 for the first main adapter. On photographs we took ourselves of pictures projected on a wall, all seven models miss the plane and the main adapters, trained on synthetic pairs only, come closer.

Adapting MASt3R and VGGT increases error on ordinary rectified pairs. DUSt3R's intervals there include no change, and two attempts to preserve MASt3R's accuracy fall short of the criteria for both tests (Sec.~\ref{sec:cost}).

\noindent Our contributions are:
\begin{itemize}\setlength\itemsep{0pt}
\item We introduce natural-image stereograms to measure the response to known disparity with the reference image held fixed. Two stereo matchers recover that disparity.
\item Seven feed-forward models show low median gains, and MASt3R's gain stays low on the examples where its correspondences are accurate. We compare these responses with errors on real pictures of depth.
\item A rank-8 update makes the depth response sensitive to how the same images are paired. We measure how it affects errors on pictures of depth and ordinary pairs.
\end{itemize}
We state the timing of the decision rules where it matters.

\section{Related work}
\paragraph{Pictures of depth as a test.}
Yao et al.\ \cite{yao2025illusion} photograph flat surfaces that carry printed pictures, inpainted regions or replayed video with a stereo camera, and report that DUSt3R and VGGT have errors in those regions close to the errors of single-image models (relative error 0.25 and 0.13, against 0.04 for a stereo network), pooled over the kinds of illusion. They also fine-tune existing models on synthetic illusion data and report a price: accuracy outside the illusion regions degrades.
Bartolomei et al.\ \cite{bartolomei2025stereoanywhere} also collect such scenes in MonoTrap, 26 real scenes of planar patterns that look deep, and test single-image models and stereo networks on it.
Closer to our probe, Nguyen et al.\ \cite{nguyen2025mirage} study single-image depth models on photographs of flat illusions and adapt one such model with LoRA.
We vary disparity while keeping the reference photograph fixed. This lets us measure the depth response to known, recoverable disparity and check separately whether a model's descriptors match accurately. Real pictures of depth are a separate test.

\paragraph{Feed-forward models as stereo estimators.}
Read as disparity or stereo depth estimators, feed-forward models are far less accurate than stereo networks: Shi et al.\ \cite{shi2026disparitysign} report this for VGGT and MASt3R, and Taamazyan et al.\ \cite{taamazyan2026nbs} for VGGT and Depth Anything 3. Tan et al.\ \cite{tan2026stereobench} compare stereo, single-image and multi-view models on eight data sets, and also run the multi-view models on single frames: on their real data VGGT has a relative depth error of 15.2\% from one frame and 14.1\% from the stereo pair.
Those tests, however, measure accuracy on ordinary scenes and therefore do not separate the two cues.
Bratuli\'c et al.\ \cite{bratulic2025priors} probe the inside of DUSt3R, VGGT and Depth Anything 3 and find that attention heads which locate correspondences carry the epipolar geometry. They evaluate pose and epipolar error. We study depth and compare the response to disparity with the accuracy of the returned matches in Sec.~\ref{sec:measure}.
DepthCues uses lightweight probes on frozen features to evaluate monocular depth cues \cite{danier2025depthcues}. Han et al.\ identify irrelevant input views using internal representations from VGGT \cite{han2026outlier}. Our test measures the response of the final depth estimate to a known change in disparity.

\paragraph{Stereo pairs made from one image.}
Watson et al.\ \cite{watson2020stereo} train stereo networks on pairs synthesised from single photographs. Their recipe makes the disparity agree with a monocular depth estimate of the picture, and among their baselines are pairs whose disparity is unrelated to the picture, which train a less accurate network.
Yao et al.\ also warp a left image with a monocular disparity map \cite{yao2025illusion}, so warping a photograph into a pair is established. We vary disparity independently of the reference photograph to measure the model response and to supervise depth that depends on the second view.
The stimulus has two older relatives. Julesz \cite{julesz1960rds} generated stereo pairs that look random to one eye and show a surface to two, and such pairs have been given to stereo networks \cite{zhong2018openworld,zhong2020displacement,wundari2025disparity}. These tests remove the picture. Geirhos et al.\ \cite{geirhos2019texture} built images whose texture and shape indicate different classes and found that ImageNet-trained networks follow the texture. Our stereograms are a cue conflict of the second kind, built for depth: the picture is present and says nothing about the relief.

\paragraph{Adapting a 3D model and keeping what it knows.}
Guo et al.\ \cite{guo2026dark3r} adapt MASt3R with LoRA for noisy low-light images, with a frozen copy of the model as the teacher. Similarly, Fan et al.\ \cite{fan2026gift} adapt depth models with rank-8 LoRA and supervise the region outside their target mask with the frozen model's own output.
Ren et al.\ \cite{ren2025fin3r} adapt DUSt3R, MASt3R, CUT3R and VGGT with rank-8 LoRA on the image encoder alone, distilling a single-image depth teacher, and freeze the decoder, which they describe as the part that handles view matching. Our adapter instead sits in that decoder and moves the model towards the second view.

\section{Natural-image stereograms}
\label{sec:stimulus}
\paragraph{Stimulus.}
A natural-image stereogram is a rectified pair made from one photograph $I$ and one disparity field $d$ that has nothing to do with the content of $I$. Figure~\ref{fig:stimulus} shows two.
We treat the photograph as paint on a smooth surface. The first view is then $I$ itself, and the second view shows the painted surface from a camera moved sideways: the pixel at $x$ in the first view appears at $x - d(x)$ in the second.
The field $d$ is a random plane plus one Gaussian bump. For an amplitude $A$ it runs from $A/3$ to $5A/3$ pixels on a $1024\times768$ canvas, with a mean close to $A$, unless that slope would fold the warp: then the varying part is shrunk. As a result no pixel is occluded, and none is invented either, because the photograph is cropped wider than the view and the second view shows image content up to its border.
We use $A \in \{16, 64, 128, 256\}$ pixels. At $A = 256$ the shrinking applies to 99\% of the stereograms, so the mean disparity is 195 pixels in the median.
As a control we also cut the photograph into blocks and shuffle them before painting, which keeps the local texture and removes the recognisable scene.

\paragraph{Parallax gain.}
For each stereogram we run the model on the pair and on the first view alone, which DUSt3R and MASt3R receive as the duplicated pair $(I, I)$ because they take two images, and take its inverse depth for the first view in both cases.
Inside a central region of the first view, away from the borders, we divide each of three maps by its median, which removes the unknown scale of a model: the two-view inverse depth, the single-view inverse depth and the true disparity $d$. We regress the first on the other two with an intercept, pixel by pixel and one stereogram at a time. The coefficient on $d$ is the \emph{parallax gain} $k$. If the two-view inverse depth is proportional to $d$, the gain is 1. A gain of 0 means that the disparity term adds no linear response after accounting for the first-view estimate.
We report the median of $k$ and a bootstrap interval over the 200 original test entries. The fitted gain can be negative or exceed 1. The training and test images come from disjoint sets of MMStar entries \cite{chen2024mmstar}. Four test photographs also appear in training under other identifiers, and four test entries repeat other test photographs. The appendix checks the results on the 192 distinct test photographs absent from training.

\paragraph{Is the stimulus fair?}
We use semi-global matching \cite{hirschmuller2008sgm} to check that the disparity can be recovered. On 50 of the same pairs this block matcher gives a median gain between 0.99 and 1.00 at every $A$.
We also evaluate a related measure on 39 real pairs from ETH3D \cite{schops2017eth3d} and Middlebury \cite{scharstein2014datasets}. There we regress, pair by pair and with the same median scaling, the change that the second view makes to a model's inverse depth on the change that would be needed to reach the ground truth. This correction gain is 0.40 for MASt3R (95\% interval 0.30 to 0.64), 0.21 for DUSt3R (0.04 to 0.36), 0.21 for VGGT (0.13 to 0.39) and 0.22 for Depth Anything 3 (0.16 to 0.29): the second view moves all four estimates towards the measured depth on these pairs.

\section{Off-the-shelf models recover little of the relief}
\label{sec:measure}
\begin{figure}[t]
\centering
\includegraphics[width=\linewidth]{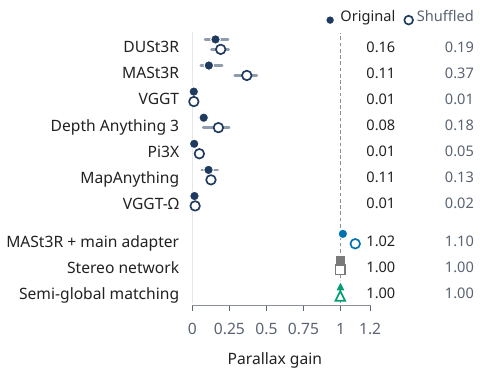}
\caption{\textbf{The tested feed-forward models respond weakly to disparity. The MASt3R adapter reaches a gain near 1 for the camera side used during training.}
We set $A = 256$ pixels. A gain of 1 corresponds to inverse depth proportional to the generated disparity. Markers show medians and 95\% bootstrap intervals over 200 test entries, or 50 for the stereo network and block matching. Filled markers use the original photographs. Hollow markers use the same photographs with their blocks rearranged, so a hollow marker to the right indicates higher gain after shuffling. Triangles mark block matching, and squares mark the trained stereo network. The adapter row shows the first of its three runs.}
\label{fig:gain}
\end{figure}

Figure~\ref{fig:gain} shows the gain at $A = 256$ pixels for DUSt3R \cite{wang2024dust3r}, MASt3R \cite{leroy2024mast3r}, VGGT \cite{wang2025vggt}, Depth Anything 3 \cite{lin2025da3}, Pi3X \cite{pi3xmodelcard}, MapAnything \cite{keetha2026mapanything} and VGGT-$\Omega$ \cite{vggtomega2026}, each given the two images and nothing else.
On photographs the median gain is 0.16 for DUSt3R, 0.11 for MASt3R, 0.01 for VGGT, 0.08 for Depth Anything 3 (0.01 for its larger Giant checkpoint), 0.01 for Pi3X, 0.11 for MapAnything and 0.01 for VGGT-$\Omega$.
For the first two, however, the medians hide a wide spread: MASt3R's gain is above 0.5 for 24\% of the photographs and below 0 for 31\% (DUSt3R: 19\% and 25\%).
Across amplitudes, the median gain from images alone is at most 0.37 on original and shuffled photographs, while it stays near 1 for block matching (every amplitude is tabulated in the appendix).
Several of these models share a lineage. The original $\pi^3$ method starts from VGGT weights \cite{wang2026pi3}. We identify the evaluation checkpoints in the appendix.
Shuffling the photograph raises the median gain to 0.37 in MASt3R and 0.18 in Depth Anything 3, so the response to disparity depends on the image context in these two models.
Shrinking the photograph to a quarter of the frame gives a gain change within $\pm0.10$ for five models by our interval criterion, while the result is inconclusive for MASt3R (median gain in the central region 0.38 at a quarter against 0.09 at the full frame) and Depth Anything 3 (0.19 against 0.05).
Without the camera pose, the plane-like part of the disparity could be read as camera rotation, so we measure the gain separately on the best-fitting plane and the remaining relief: among the seven models, the highest median gains are 0.17 on the plane and 0.13 on the remaining relief.
Across the seven checkpoints, a higher gain does not mean fewer real-scene failures: it tends to accompany more large errors in real scenes (rank correlation 0.85). The gain measures a response to imposed disparity, and we assess real-scene failures separately.

\paragraph{A trained stereo network recovers the relief.}
We use a trained stereo matcher from the Fast-FoundationStereo family \cite{wen2025fastfoundationstereo}. We run the released C-Fast-FoundationStereo checkpoint at $512\times384$. On 50 photographs and their shuffled versions, its median gain rounds to 1.00 at every amplitude.
This reference and three of the models (Pi3X, MapAnything, VGGT-$\Omega$) were added after the other runs.

\paragraph{Accurate matches are available.}
We match points using reciprocal nearest neighbours on descriptors from MASt3R. Across amplitudes, the median of the per-stereogram median horizontal errors is 0.31 to 0.42 pixels at a 512-pixel input width. At the largest amplitude, we find a median of 1,171 matches in the measured region, and on 196 of 200 stereograms their median horizontal error is at most 2 pixels. Yet even on those 196 stereograms, the median depth gain is only 0.13. On the 192 distinct test photographs, the returned matches cover about 1.6\% of the model pixels in the regression region (appendix).

\paragraph{Knowing the camera helps only in part.}
Two models take camera input. With the true relative pose, Depth Anything 3 rises from 0.08 to 0.21 (0.17 to 0.26), and MapAnything, given the intrinsics too, from 0.11 to 0.45 (0.38 to 0.49), the highest gain of any unmodified model we tested.

\section{An adapter as a probe}
\label{sec:repair}
\paragraph{Adapter.}
We add rank-8 LoRA matrices \cite{hu2022lora} to the attention layers of MASt3R's two decoders (2.06 million trainable parameters, with all other parameters frozen) and train for 5{,}000 steps on one 12\,GB GPU with the point regression loss of DUSt3R \cite{wang2024dust3r} (settings in the appendix).
The training target for a stereogram needs no dataset ground truth, because the rays of the first view come from the frozen model's own single-view output, the depth along each ray comes from the disparity we drew, and the second view's points follow from the warp.
The 100 training entries contain 94 distinct photographs by file hash. The reported adaptation runs use the original training mixture.

\paragraph{Training mixtures.}
We compare five training mixtures (the appendix draws four). Besides stereograms they contain \emph{duplicated pairs} $(I, I)$, whose target is the frozen model's single-view output, and \emph{consistent pairs}, warped with a disparity proportional to the frozen model's inverse depth for the photograph, so picture and parallax agree.
The adapter \emph{taught by the \base{}} also gets real stereo photographs without ground truth from Flickr1024 \cite{wang2019flickr1024}, on which it must reproduce the frozen model's two-view output.
The \emph{control} has the main adapter's optimiser, steps and synthetic warps and sees no pair in which picture and parallax disagree.
The \emph{second control} changes one thing: each consistent pair gives way to one whose disparity follows that inverse depth raised to a random power between 0.5 and 2, so near and far follow the picture while the amount of relief must be read from the second view.
The main adapter was trained three times and each control twice with different seeds, the other two once.

\paragraph{Stereogram response after adaptation.}
With the main adapter the gain at $A = 256$ is 1.02 (95\% interval 1.00 to 1.03), against 0.11 before (Fig.~\ref{fig:gain}, Table~\ref{tab:results}). Two further runs give 1.00 (0.99 to 1.01) and 1.03 (1.02 to 1.03).
The pattern holds at ranks 4 and 16 (one run each): gains of 1.02 and 1.04, no scene of Sec.~\ref{sec:illusion} above 0.10, and ordinary-pair factors of 1.47 (1.26 to 1.80) and 1.61 (1.38 to 1.85).
The adapter was trained on planes with one bump, yet on reliefs it never saw the gain is 0.99 for terraces with depth steps, 0.90 for sinusoids, 0.90 for a vertical camera shift and 1.04 for a larger amplitude ($A = 384$).
The median single-view error on the real scenes changes little (ratio 0.99, 0.97 to 1.01).
In all these tests, however, the second camera is on the side used in training, and Sec.~\ref{sec:side} tests the other side.
The control lowers the gain to 0.04 (0.02 to 0.07) and 0.06 (0.03 to 0.10) in its two runs, and the second control raises it to 0.29 (0.23 to 0.40) and 0.44 (0.30 to 0.53). The adapted gain depends on the pairing. At $A=128$, the first main adapter has a gain of 0.98 on matched views, which drops to $-0.002$ when the same disparity warps an unrelated second photograph with its blocks shuffled (paired difference 0.980, 0.965 to 0.995). Exchanging only the pairings among the same images, in 96 blocks of photographs, lowers the gain from 0.98 to $-0.001$, a matched-to-crossed difference 0.92 (0.83 to 0.98) larger than the unmodified model's (appendix).

\paragraph{Other models.}
We trained the main adapter's recipe twice on DUSt3R, with the same code and number of steps. Its gain rises from 0.16 to 1.00 (0.98 to 1.01) and 1.05 (1.04 to 1.06). The control, trained once on DUSt3R, lowers it to 0.03 (0.02 to 0.06). MASt3R was initialised from DUSt3R, so the two networks are not independent.
For another model family, we trained one VGGT adapter with both camera sides (Sec.~\ref{sec:side}). It sits in the attention layers of all 48 aggregator blocks and is trained on both frames' depth. Its gain rises from 0.01 to 1.01 (1.00 to 1.03), and 1.01 (1.00 to 1.02) on mirrored stereograms. Unmodified VGGT has only one of the 83 scenes of Sec.~\ref{sec:illusion} above 0.10, so there is no tail to remove (none when adapted). Yet its error rises by a factor of 2.07 (1.66 to 3.19) on the ordinary pairs of Sec.~\ref{sec:cost} and 2.30 (1.87 to 2.98) on its two-view Robust MVD test.

\section{Real pictures of depth}
\label{sec:illusion}
A stereogram is an artificial conflict between picture and parallax, but the conflict also arises wherever a flat surface shows a picture of depth, such as a poster, a print or a screen.
\paragraph{Data and protocol.}
We use the real split of the 3D-Visual-Illusion data of Yao et al.\ \cite{yao2025illusion}: rectified stereo frames with ground-truth disparity and a mask of the region that carries the picture.
Our download has 455 frames in 83 scene folders. We fixed the protocol before running any model: centre crop to 4:3, one median scale per frame, the median over pixels of the absolute relative depth error inside the mask, and the median over a scene's frames as that scene's value. 453 frames have enough valid pixels.
Intervals resample scenes and, separately, 52 groups of scenes that share a name. A rule is met only if it holds under both.

\begin{figure*}[t]
\centering
\includegraphics[width=\linewidth]{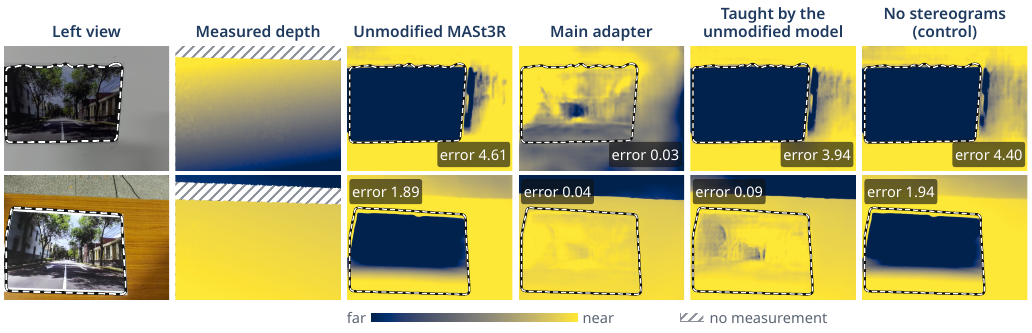}
\caption{\textbf{The main adapter brings the predicted depth of printed pictures closer to the paper.} The control repeats the failure in both scenes. The adapter trained to match the \base{} on ordinary pairs repeats it in the first scene.
The rows show the two scenes with the largest error for the \base{}. The dashed outline marks the picture, and hatching indicates missing measurements. Each row displays the 2nd to 98th percentile of measured depth. This range spans only 30\% of the median depth in the first scene, making the main adapter's 3\% error visible as texture. The number under each map is the median relative depth error inside the outline for that frame.}
\label{fig:maps}
\end{figure*}

\paragraph{The \base{} fails in a tail of scenes.}
The \base{} uses the second view in most of these scenes: its error inside the mask is lower with two views than with one in 95\% of scenes, and its median scene error is 0.016, close to block matching (0.012).
But 10 of the 83 scenes have an error above 0.10 and 17 are above 0.05, against 0 and 4 for block matching and 0 and 2 for the stereo network of Sec.~\ref{sec:measure}. The worst are posters of a receding street, where the model places the inside of the poster far behind the wall. Figure~\ref{fig:maps} shows two of them.

\begin{figure*}[t]
\centering
\includegraphics[width=\linewidth]{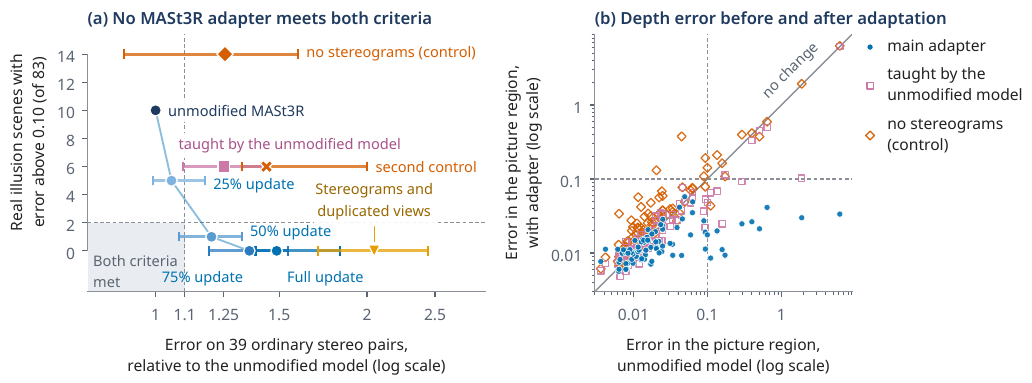}
\caption{\textbf{The tested MASt3R adapters trade off error on ordinary pairs and failures on illusion scenes. None meets both criteria.}
In (a), each point is a training mixture or a scaled update. The horizontal axis is the median ratio of adapted to unmodified error on 39 ordinary pairs, with a 95\% interval over 19 scene groups. The vertical axis counts scenes with error above 0.10 inside the picture, out of 83. The line joins the \base{} to the main adapter as the update grows from 0 to 1 in steps of 0.25. The shaded corner has at most two failures and a ratio of at most 1.10, and the rule requires the full interval to lie in it. We wrote the ratio limit after we had seen the full-strength result of the main adapter on ordinary pairs. In (b), each point is a scene tested with one of three adapters. Points below the diagonal have lower error after adaptation. Dashed lines mark 0.10. Both panels show first runs.}
\label{fig:tradeoff}
\end{figure*}

\paragraph{The main adapter reduces large errors.}
Figure~\ref{fig:tradeoff}b shows the change in each scene. With the main adapter, no scene exceeds 0.10 and one exceeds 0.05. The 90th percentile of scene errors falls from 0.130 to 0.028.
On the 66 scenes the \base{} already handles, the adapter changes the error by a median of $-0.001$.
The two rules for this comparison, at most 2 scenes above 0.10 and a 90th percentile of at most half the \base{}'s, were written after the tail was seen with the first adapter (stereograms and duplicated views) and before the main adapter was trained. An earlier rule on the median scene was not met (a factor of 0.82, where it asked for 0.80).
The second and third training runs also meet them, each with no scene above 0.10 and two above 0.05. DUSt3R behaves alike: unmodified it fails in 6 of the 83 scenes and with its adapter in none, in both runs, although its first run misses the percentile rule narrowly (a factor of 0.52) while its second meets both.

\paragraph{The training mixture affects real-scene errors.}
The main adapter repairs all 10 failing scenes, in 8 of the 52 scene groups, and breaks none in each run (exact paired test over groups, $p = 0.008$). The control, in contrast, has 14 scenes above 0.10 (13 in its second run): 5 and 4 scenes fail that did not fail before and 1 recovers, which the same test does not separate from no change ($p = 0.25$). Its median scene error inside the picture region also rises by a factor of 1.39 (1.23 to 1.52), and in Fig.~\ref{fig:maps} it keeps the hole behind the poster.
The control met the criterion for an unsuccessful transfer, fixed before its training: it failed the tail rule and left at least five scenes above 0.10. The DUSt3R control agrees: it has 12 such scenes against 6 without it (6 newly failing, in 2 further groups, and none repaired). The control and the main mixture differ in cue agreement and in whether the target requires the second view. The second control, whose target requires it, lies between them: both its runs repair 4 of the 10 failing scenes and break none, but the same 6 stay above 0.10, again an unsuccessful transfer.

\paragraph{A second set and other alignments.}
MonoTrap \cite{bartolomei2025stereoanywhere} cannot confirm the result: we had fixed that it tests the removal of a tail only if the \base{} fails in at least 3 of the 12 groups we sorted its scenes into, and it fails in one.
With scale estimated outside the pictures, an alignment we chose after the runs, the main adapter reduces the scenes above 0.10 from 20 to 7 for MASt3R and 15 to 9 for DUSt3R, and the stereo network has 6 (appendix).

\begin{figure}[t]
\centering
\includegraphics[width=\linewidth]{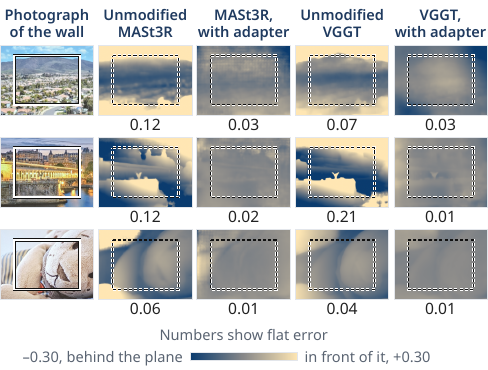}
\caption{\textbf{Unmodified models predict relief in photographs of a picture projected on a flat wall. The adapters predict surfaces closer to a plane.}
Maps show inverse depth minus its best affine fit, divided by its median, on one colour scale saturating at $\pm 0.30$. Grey marks the fitted plane. The flat error under each map is the median absolute deviation inside the rectangle. We chose two Commons pictures near the upper quartile and median of unmodified MASt3R's error, averaged over pairs and input orders. The last row is our own picture. Rows show the first pair in its first order.}
\label{fig:projected}
\end{figure}

\paragraph{Projected pictures, photographed by hand.}
\label{sec:projected}
We projected 30 photographs of scenes with depth on a wall (29 public-domain pictures from Wikimedia Commons, one of ours) and photographed each from three hand-held phone positions. Figure~\ref{fig:projected} shows three examples where adaptation reduces the predicted relief.
A camera that looks at a plane sees an inverse depth that is affine in the pixel position, whatever the tilt. The \emph{flat error} of a depth map is therefore the median absolute deviation of its inverse depth from the best affine fit, divided by the median inverse depth: 0 for a plane, with no ground truth needed.
The readout, a threshold of 0.02 and the rules were fixed on separate photographs of prints before these were taken. The photographs were framed wider than planned, so before running any model we cropped each about its centre to the inside of the projection.
26 pictures with 51 pairs pass the checks. A homography explains at least 81\% of the feature matches in every pair, in line with a flat wall. We average the two input orders and the available pairs within each picture, then take the median and bootstrap 95\% intervals over pictures.
All seven unmodified models miss the plane: their median flat error is 0.08 to 0.15, each with a lower interval end above 0.02, and at most 5 of the 26 pictures are below 0.02.
The main adapter lowers MASt3R's error to 0.53 of its unmodified value (0.39 to 0.63, and 0.54 and 0.51 in the other runs) and to 0.46 of the control's (0.37 to 0.54), while both control runs have 1.09 against the \base{}. Training on both camera sides (Sec.~\ref{sec:side}) lowers the ratios to 0.21 and 0.19, with 16 and 12 pictures below 0.02. The VGGT adapter lowers the ratio to 0.27 (0.17 to 0.73), and the DUSt3R ratios are 0.60 and 0.63, with upper interval bounds of 0.99 and 0.97.

\section{The cost on ordinary pairs}
\label{sec:cost}
\begin{table*}[t]
\centering
\small
\begin{tabular}{@{}l@{\hspace{10pt}}c@{\hspace{10pt}}cc@{\hspace{10pt}}cc@{}}
\toprule
 & Parallax gain & \multicolumn{2}{c}{Illusion scenes above} & \multicolumn{2}{c}{Error factor on ordinary pairs} \\
\cmidrule(lr){3-4}\cmidrule(l){5-6}
Training mixture & (stereograms) & 0.10 & 0.05 & 39 pairs & 38 pairs after offset correction \\
\midrule
\tabinput tables/results_table.tex
\bottomrule
\end{tabular}
\caption{\textbf{The adapters on the three tests.} We report median parallax gain over 200 test entries at $A = 256$. The centre columns count scenes above each error threshold inside the picture region, out of 83. On ordinary pairs we report the median of the adapter-to-base error ratios, where lower is better. The offset-corrected comparison was added after the original test. The 95\% intervals resample test entries for gain and scene groups for ordinary-pair errors. Each row shows one MASt3R or DUSt3R training run. A dash means not measured.}
\label{tab:results}
\end{table*}

\paragraph{Ordinary pairs get worse.}
On the 39 real pairs of Sec.~\ref{sec:stimulus} the main adapter raises the two-view error of the \base{} by a median factor of 1.49 (1.39 to 1.83 over 19 scene groups), and 33 of the 39 pairs get worse. Our retention rule asked for at most 1.10 at the upper end of the interval and was not met. We wrote it after we had seen this result and that of the first adapter, and before any other adapter was evaluated on these pairs. An earlier rule, fixed before any adapter result, asked that the ratio of the two median errors be at most 1.05 at the upper end of its interval, and it is not met either (1.73, 1.04 to 2.40). Two further runs have factors of 1.38 (1.21 to 1.58) and 1.83 (1.55 to 2.12) and fail it as well.
The ETH3D split of Robust MVD contains 104 samples from 13 sequences \cite{schroeppel2022robust}. In our two-view test the corresponding ratio is 1.67 (1.39 to 2.15), and the error increases in all three MASt3R runs.
On the 39 rectified pairs, the DUSt3R adapter gives 0.93 (0.84 to 1.14) and 1.06 (0.88 to 1.17). Both intervals reach above the retention limit of 1.10. On the two-view Robust MVD split its ratios are 1.32 and 1.43, both above the preset cost margin.

\paragraph{Preserving accuracy on ordinary pairs.}
A LoRA update can be scaled after training, which moves the weights along the line between the \base{} and the adapted model, as the weight interpolation of Wortsman et al.\ \cite{wortsman2022wiseft} does. We fixed a grid of strengths and the selection rule before we evaluated the scaled updates (Fig.~\ref{fig:tradeoff}a), although the full-strength result on ordinary pairs was already known. At strength 0.25 the ordinary pairs are almost unharmed (1.05) and 5 illusion scenes remain above 0.10. At 0.50 only one remains, but the factor is 1.20 (1.08 to 1.33). Both errors change monotonically, and no grid strength meets both rules.
The second remedy is a common way to keep a model's abilities during adaptation, which is to make it reproduce a frozen copy of itself on ordinary data \cite{guo2026dark3r,fan2026gift}.
The adapter trained this way has a factor of 1.25 (1.09 to 1.41) and a gain of 1.04, but 6 illusion scenes again exceed 0.10 (Fig.~\ref{fig:tradeoff}), and its errors on the 17 scenes where the \base{} is above 0.05 follow those of the \base{} (log-error correlation 0.84, against 0.31 for the main adapter).
This closer agreement is consistent with the adapter keeping some errors of its training targets.

\paragraph{How camera offsets affect the cost.}
The 39 pairs are of two kinds. Every disparity of the 12 Middlebury pairs carries a constant offset, which the authors introduced to keep disparities positive \cite{scharstein2014datasets}, whereas no training stereogram has such an offset.
We set one pair with a very large offset aside before these runs. After shifting the right image in the other 11 pairs, the main adapter lowers the error to 0.72 of the \base{}'s (0.62 to 0.85). The 27 ETH3D pairs have small disparities and no offset, and there the ratio stays at 1.44 (1.39 to 1.55). The ratio across all 38 offset-free pairs is 1.19 (0.77 to 1.42).
This readout, however, was added after the split by data set was seen and does not replace the original retention rule, which failed.
Both controls also have factors above 1 in both pair columns of Table~\ref{tab:results}. The control's correction gain falls from 0.40 to 0.16 in its first run, while the main adapter reaches 0.48.
The DUSt3R adapter's error ratios on the offset-free pairs are 0.86 and 0.88, with both intervals below 1, unlike MASt3R's.

\section{The camera side}
\label{sec:side}
The original training mixture and the preceding stereogram tests place the second camera on the same side.
We first observed a dependence on the reference view on flat sheets from Middlebury 2001 \cite{scharstein2002taxonomy}. To measure that dependence, we fixed the decision rules and mirrored both images in each stereogram and illusion pair, placing the second camera on the other side.
Mirroring changes the \base{}'s gain from 0.11 to 0.17, and it still has 10 scenes above 0.10. At $A = 256$, the three adapted runs have gains of 0.66 (0.36 to 0.74), 0.75 (0.72 to 0.79) and 0.03 ($-0.26$ to 0.51), and at $A = 16$ they reverse the sign of the relief, with gains of $-0.97$, $-0.81$ and $-1.21$. In those runs, 7, 6 and 7 mirrored scenes remain above 0.10, and the two DUSt3R runs behave alike (appendix).

We trained two MASt3R adapters that mirror the pair half the time (Table~\ref{tab:results}).
Their gains are 1.07 and 1.02 on original and 1.00 twice on mirrored images, neither side has an illusion scene above 0.10, and both runs meet the stereogram and illusion criteria on both sides.
Their ordinary-pair factors are 1.93 (1.50 to 2.31) and 1.88 (1.52 to 2.12), so one-sided training does not explain the cost of Sec.~\ref{sec:cost}.

\section{Limitations}
We adapt three of the seven models, and the VGGT and shuffled-photograph results each come from one training run. The tail criteria were fixed after we evaluated the first adapter on the same 83 scenes, the retention rule after the first two adapters had been evaluated on the ordinary pairs, and the two-view Robust MVD test shares six sites with the smaller rectified comparison. The projected pictures come from one wall, projector and evening, and we selected the images and decided how to crop the frames after inspecting the photographs.

The main synthetic reliefs are smooth and the warp has no occlusions. Since the second image changes with the warp, single-image warp cues and binocular matching could both raise the gain. The second control varies the amount of relief, not its ordering, and its training loss on those pairs stayed over twice the control's, so it only partly separates cue agreement from the need for a second view. In one MASt3R run whose targets also need the second view, shuffling the stereogram photographs in training gives a test gain of 0.96 and large-error counts of 2 and 10 under the two alignments (appendix). Following the parallax is not always right: repeated patterns such as stripes make stereo matching return wrong depth \cite{bhupathiraju2026illusion}, and we did not test whether the adapted models inherit that weakness.

\section{Conclusion}
A feed-forward 3D model can return accurate matches while its depth changes little with the disparity: MASt3R's descriptors match our stereograms with a median horizontal error below half a pixel, yet from images alone none of the seven models has a median gain above 0.16 on photographs at the largest disparity. In the three models we adapted, a low-rank update raises the gain to about 1 on the camera side used in training. It makes MASt3R's depth more sensitive to which views correspond and lowers the count of large errors on real pictures of depth, but increases error on ordinary pairs for MASt3R and VGGT, and no MASt3R adapter met both the illusion and the ordinary-pair criteria. Accuracy on ordinary scenes, where picture and parallax often agree, leaves the cues hard to separate, so we suggest reporting the parallax gain beside it.

\section*{LLM Usage Statement}
Claude Code (Anthropic) and Codex (OpenAI) helped implement the stimulus and evaluation code, prepare data, run experiments, analyse results and draft text and figures. Codex and isolated GPT readers checked citations against the public sources. Claude and GPT models gave feedback on drafts, including a pre-submission review by Claude Fable 5.2. The author directed the work and takes responsibility for the methods, analysis and manuscript.

{
    \small
    \bibliographystyle{ieeenat_fullname}
    \bibliography{refs}
}

\clearpage
\appendix
\section*{Appendix}
\section{Images and stereogram construction}

We draw images from the coarse perception, fine-grained perception and instance reasoning categories of MMStar \cite{chen2024mmstar}. We permute the entries with NumPy's default generator and seed 20261108, and we call an image eligible if its shorter side is at least 336 pixels and its most frequent RGB triplet covers at most 20\% of the pixels. The first 200 eligible entries form the test set and the next 100 the training set, and the split manifest lists their identifiers together with the benchmarks from which MMStar obtained the images.

Figure~\ref{fig:stimulus} illustrates two reliefs applied to one CC0 photograph, \emph{Alley between Bootham Terrace and Queen Anne's Road} by Malcolmxl5 on Wikimedia Commons, for which we use $A=256$ and set the image identifiers in the random seeds to 1001 and 1005. This photograph is separate from the quantitative test, and the figure manifest identifies its source page and records the image hash.

We resize each photograph to cover a canvas of $1472\times768$ pixels and take its central crop, whose leftmost 1024 columns are the first view. The relief follows a function $n(x,y)$, which is a plane plus a Gaussian bump, shifted and rescaled to the interval $[0,1]$, and before capping the slope the disparity field is $A/3+(4A/3)n(x,y)$. When the largest difference between horizontally adjacent values of the varying term exceeds 0.5 pixels, we multiply that term by the factor that brings this difference to 0.5 pixels. The warp would fold only at a difference of 1 pixel, so this cap is the safeguard that the main text describes, applied with a margin. To form the second view we solve $x=x'+d(x,y)$ iteratively and sample the wider crop at $x$. For the shuffled condition we permute 64-pixel blocks before drawing the relief.

The regression region spans the middle 70\% of the canvas in each direction, and from the left we also remove all columns within the largest disparity plus 8 pixels of the image boundary. We divide each inverse-depth or disparity map by its own median in this region. This division removes the overall scale of each map, so the gain measures the relief inside the region and not a change in overall depth. We then fit an intercept and two coefficients by ordinary least squares, and the coefficient on the generated disparity is the parallax gain. Because the fit is unconstrained, the gain can be negative or exceed 1, and the coefficients need not add to 1. We bootstrap over test entries for the original comparisons. For the plane comparison, we fit an affine plane to the normalized disparity within this region, replace the original disparity predictor with the centred fitted plane and its residual, and fit both coefficients in the same regression.

Some MMStar entries share a photograph. When we hash the original image bytes we find 94 distinct photographs in the 100 training entries and 196 in the 200 test entries, and four test photographs also appear in training. We remove those four and keep the lowest identifier when a test photograph appears more than once, which leaves 192 test photographs. Table~\ref{tab:deduplicated} compares the median gains at the largest disparity for both sets. The seven unmodified models span the same rounded range, 0.01 to 0.16, and the tested adapters still have gains close to 1. MASt3R has a median horizontal match error of at most 2 pixels on 189 of the 192 distinct test photographs. For this model the ratio of median gain on original and shuffled photographs is 0.303 on both sets and therefore misses the preset threshold of 0.300 or lower. The comparison uses the same trained weights.

\begin{table}[t]
\centering\footnotesize
\setlength{\tabcolsep}{3pt}
\begin{tabular}{@{}lccc@{}}
\toprule
Model & All 200 & Unique 192 & 95\% interval \\
\midrule
\tabinput tables/mmstar-deduplicated.tex
\bottomrule
\end{tabular}
\caption{Median gain at $A=256$ before and after removing repeats and test photographs present in training. The last column resamples the 192 retained photographs.}
\label{tab:deduplicated}
\end{table}

\section{Checkpoints and correspondence}

Table~\ref{tab:amps} reports the gains by amplitude and condition. The runs use DUSt3R's 512-pixel DPT checkpoint, MASt3R's 512-pixel metric checkpoint, VGGT-1B, DA3-LARGE-1.1, Pi3X, MapAnything, and the 416-pixel reproduction checkpoint of VGGT-$\Omega$, and the code archive lists the specific revisions in its model manifest and in the scripts that load the later models. The stereo network in our tables is the C-Fast-FoundationStereo checkpoint of that work, run at $512\times384$ pixels. For Pi3X we use the repository's released Pi3X weights and resize to $574\times434$ pixels. We evaluate MapAnything without edge or confidence masking, and when we give it cameras we use a 60-degree horizontal field of view for both images, an identity reference pose and a pure sideways translation. DUSt3R and MASt3R take two images, so for the single-view output they receive the duplicated pair $(I, I)$. The other five models can take a single frame and receive the first view alone. We also ran two checkpoints that the table does not list, the first public VGGT-$\Omega$ checkpoint and DA3-Giant, which give median gains of 0.00 and 0.01 at $A=256$, respectively.

\begin{table}[t]
\centering\footnotesize
\setlength{\tabcolsep}{4pt}
\begin{tabular}{@{}lcccc@{}}
\toprule
 & \multicolumn{4}{c}{Disparity setting $A$ (px)} \\
\cmidrule(l){2-5}
Method & 16 & 64 & 128 & 256 \\
\midrule
\tabinput tables/gain_table.tex
\bottomrule
\end{tabular}
\caption{Median parallax gain on original and shuffled photographs respectively. Each model is evaluated on 200 photographs and each stereo matcher on 50.}
\label{tab:amps}
\end{table}

We also compare each original pair with a pair that has the same reference view and generated disparity, but uses a different photograph with its blocks shuffled to render the second view. Table~\ref{tab:unrelated} reports this paired comparison at $A=128$. On the unrelated pairs all median gains are within 0.003 of zero, while the three main MASt3R runs, the first main DUSt3R run and the VGGT adapter have gains near 1 on matched pairs. The table uses the 192 distinct photographs, while the interval in the main text is the one over all 200 entries, where the paired difference of the first main adapter is 0.980 [0.965, 0.995]. This check changes both the availability of correspondences and the content of the second view, whereas the reassignment described next keeps the same pixels in the inputs and changes only their pairing.

\begin{table}[t]
\centering\footnotesize
\setlength{\tabcolsep}{3pt}
\begin{tabular}{@{}lrrr@{}}
\toprule
Model & Matched & Unrelated & Paired difference \\
\midrule
\tabinput tables/unrelated-view.tex
\bottomrule
\end{tabular}
\caption{Median gain on matched and unrelated image pairs at $A=128$. The difference column reports the median of per-entry differences. The analysis uses the 192 distinct test photographs absent from the training split.}
\label{tab:unrelated}
\end{table}

\paragraph{Reassigning the same views.}
We form 96 blocks, each holding two distinct test photographs, excluding any photograph seen during adaptation, and warp both photographs of a block with the same disparity at $A=128$. The model receives each left image twice, once with its matching right view and once with the other photograph's right view, which means that the same pixels appear in the left and right inputs under both assignments. Within a block we average the two gains of each assignment. Every summary below is a median over the 96 blocks, and its interval resamples blocks. We subtract the crossed from the matched gain inside each block before taking the median, and the increase is the median over blocks of the adapter's difference minus the unmodified model's difference in the same block. The matched-minus-crossed gain is 0.076 [0.001, 0.150] for unmodified MASt3R and 0.980 [0.968, 0.995] with its first main adapter, and the increase in this paired effect is 0.918 [0.831, 0.982]. With the adapter the median gain is 0.978 [0.969, 0.993] under the matched assignment and -0.001 [-0.012, 0.004] under the crossed one, against 0.081 [-0.009, 0.156] and -0.003 [-0.009, 0.002] for unmodified MASt3R. The adaptation therefore increases how strongly the depth response depends on the pairing of the images.

To measure the matches that MASt3R's descriptors provide, we compute reciprocal nearest neighbours with dot-product similarity on these descriptors, using an eight-pixel initial subsampling stride, and we keep the matches whose first-view point lies in the regression region. For each stereogram we take the median absolute difference between the matched horizontal displacement and the generated disparity, in pixels at the model's input resolution. At $A=16,64,128,256$, the numbers of stereograms with median error at most 2 pixels are 200, 200, 197 and 196, respectively, out of 200, and at the largest setting the median number of retained matches per stereogram is 1,171. MASt3R's natural-to-shuffled gain ratio is 0.303 at $A=256$, just above the threshold of 0.300 set for that comparison.

\section{Adapter training}

\begin{figure}[t]
\centering
\includegraphics[width=\linewidth]{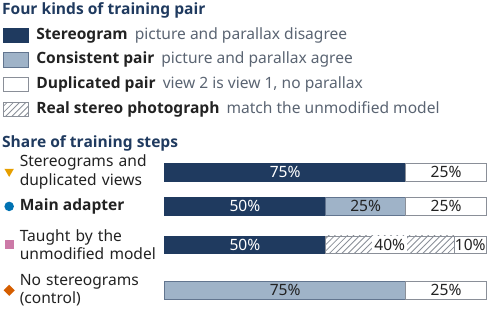}
\caption{Four training mixtures, with the proportion of updates allocated to each type of pair. The main adapter uses stereograms, consistent pairs and duplicated views. The control replaces the stereograms with consistent pairs.}
\label{fig:mixtures}
\end{figure}

Figure~\ref{fig:mixtures} shows the training mixtures. For MASt3R and DUSt3R we train with AdamW for 5,000 steps, with a learning rate of $5\times10^{-5}$, no weight decay and two examples per update, which we accumulate one example at a time while the original model parameters stay frozen. We sample the disparity setting log-uniformly between 16 and 256 pixels at the generator resolution, and the two-sided adapter also mirrors training pairs with probability one half.

The stereogram target starts from the rays that the frozen model gives on the duplicated first view. We place points on those rays at inverse depth proportional to the generated disparity and map the points into the second image using the warp. For the point regression loss we divide the predicted points of both views by their mean distance from the origin of the first camera, taken over the valid pixels of the two views together, we normalize the target points in the same way, and we then average the Euclidean pointwise differences over those pixels. For the mixture with real stereo pairs, the two-view output of the frozen model provides the target on the Flickr1024 training set \cite{wang2019flickr1024}. The VGGT adapter instead uses depth supervision for both images. The main text's fifth mixture, the second control, has the control's proportions and is therefore not drawn in Figure~\ref{fig:mixtures}, and Section~\ref{sec:further} describes how its consistent pairs differ.

\section{Errors on pictures of depth}

Our download of the real test split of the illusion dataset \cite{yao2025illusion} has 455 frames across 83 scene folders. The authors of the dataset report 72 real scenes and 617 frames \cite{yao2025illusion}, and we could not match these counts to the public archive. We use every scene folder in the test folder of the release that we downloaded, and the code archive records this release (revision 2724d6d9) together with the hash of the downloaded file. Our scene counts therefore describe this release and are not directly comparable with the counts that the authors report. We take the centre crop to 4:3 of both images and of the labels, and require at least 500 valid pixels inside the picture region and at least 500 outside it, which leaves 453 frames in the primary evaluation of MASt3R and its adapters. Because several folders hold variants of one scene, we group the scenes by stripping trailing digits from their folder names, yielding 52 groups. To score each frame we scale its prediction by the ratio of the measured and predicted median depths on valid pixels and take the median absolute relative error inside the mask, and the error of each scene is the median over its frames. For the paired test, a group fails if any scene in it exceeds the threshold. We say that an adapter repairs a scene when the scene's error is above 0.10 for the unmodified model and at most 0.10 with the adapter, and that it breaks a scene in the opposite case. A repaired scene has only crossed this threshold, so some error can remain in it, and the counts depend on the alignment. As in the main text, intervals resample scenes and, separately, the 52 groups, and a rule counts as met only if it holds under both.

Table~\ref{tab:alignments} compares alternative alignments for the same release. We chose these alternatives after the runs, so they describe the results and no rule of the main text uses them. The adapter rows are the first training run of each mixture. With the scale from outside, a frame's scale is the ratio of the median depths over the valid pixels outside the picture. With scale and shift, we fit both by least squares in inverse depth over all valid pixels and score the same error inside the picture. For the last column we divide the median predicted depth inside the picture by the median outside it, compare this ratio with the same ratio of the measured depths, and take the median over a scene's frames. For the outside-region scale, the first runs of the main MASt3R and DUSt3R adapters have 7 and 9 scenes above 0.10, and the stereo network has 6. Its 6 failing scenes are disjoint from MASt3R's 7 and overlap with 5 of DUSt3R's 9. Counted by group under the same scale, the first run of the main MASt3R adapter reduces the number of failing groups from 14 to 6 and introduces no new failing group, whereas DUSt3R's first run moves from 12 to 8, including two newly failing groups, and the two-sided exact test for this last comparison gives $p=0.289$. Fitting both scale and shift in inverse depth can make a nearly planar prediction almost constant, and its smaller errors therefore answer a different question.

\begin{table}[t]
\centering\footnotesize
\setlength{\tabcolsep}{2.4pt}
\begin{tabular}{@{}lcccc@{}}
\toprule
 & \multicolumn{3}{c}{Error above 0.10 / 0.05} & Step off \\
\cmidrule(lr){2-4}
 & one & scale from & scale and & by 1.10 \\
 & scale & outside & shift & / 1.05 \\
\midrule
\tabinput tables/audit_table.tex
\bottomrule
\end{tabular}
\caption{Counts over the 83 real illusion scenes under different alignments. The last column counts the scenes in which the ratio of depths inside and outside the picture is off from the measured ratio by a factor of more than 1.10 (first number) or more than 1.05 (second number), in either direction.}
\label{tab:alignments}
\end{table}

We also evaluate the MonoTrap images from Stereo Anywhere \cite{bartolomei2025stereoanywhere}. We group its 26 pairs into 12 setups for this evaluation, of which one exceeds 0.10 for unmodified MASt3R. We had set a minimum of three failing groups to test removal of large errors, so this set contributes descriptive evidence, namely a mean error across pairs of 0.061 for the unmodified model, 0.043 with the main adapter and 0.116 with the control.

\section{Photographs of projected pictures}

We use 26 images with at least one valid pair of photographs, including 25 images from Wikimedia Commons and one of our own, and the archive includes the Commons source and credit for each Commons candidate, including the two Commons examples in the main text. Each of the 51 retained pairs is evaluated twice, once in each order. For a given prediction we fit an affine function to the inverse depth in the central region, take the median of the absolute residuals and divide it by the median inverse depth in that region. We then average the available pairs and orders within each picture before reporting a median and bootstrap interval across pictures.

The projected pictures were captured on one wall using one camera and projector. From these captures we set aside two pictures with colour bands and two whose crop height was below 384 pixels, and a retained pair requires matching lens and zoom, at least 200 SIFT matches, at least 75\% homography inliers and an estimated translation of at least 0.05 times the distance to the plane. We decided on the central cropping after the photographs were seen, and the display boundary motivated it.

\section{Cost on ordinary rectified pairs}

We take 27 pairs from ETH3D \cite{schops2017eth3d} and 12 from Middlebury \cite{scharstein2014datasets}. We centre crop the images, align predicted depths by the ratio of medians on valid pixels and compute median absolute relative error per pair. The error factor in the main text is the median over pairs of the adapted model's error divided by the unmodified model's error on the same pair, so a factor above 1 means that the adapter raises the error on the typical pair, and we bootstrap this median paired ratio over the 19 scene groups. The retention rule of the main text asks for at most 1.10 at the upper end of this interval. We wrote this rule after we had seen the results of the first two adapters on these pairs. The first adapter was trained on stereograms and duplicated views. The second is the first run of the main MASt3R adapter. The saved result files of every other adapter that we report on these pairs, including the second and third runs of the main MASt3R adapter, were last modified after we wrote the rule. Before any adapter result on these pairs existed, we had fixed an earlier rule. Under that rule we took the median two-view error over the pairs for each model and divided the adapted model's median by the unmodified model's median, and one of its conditions was that the upper end of the interval of this ratio be at most 1.05. Both adapters fail both rules. For the adapter trained on stereograms and duplicated views, the rule of the main text gives a factor of 2.048 [1.705, 2.444] and the earlier rule a ratio of medians of 2.715 [1.493, 4.162]. For the first run of the main MASt3R adapter, the rule of the main text gives a factor of 1.487 [1.388, 1.832] and the earlier rule a ratio of medians of 1.728 [1.035, 2.401]. The later rule therefore gives the same verdict as the earlier one for both adapters. We set the grid of strengths and the rule for choosing a strength before we evaluated the scaled updates at 0.25, 0.50 and 0.75, but by then we had already seen the result on the ordinary pairs for the first run of the main MASt3R adapter, which is the point at full strength, and the same point appears in panel (a) of the trade-off figure. On 11 Middlebury pairs, a post hoc check removes the principal-point offset by shifting the right image. We set aside the remaining pair before any run of this check because of its large offset, which leaves 38 pairs in the resulting set. The original 39-pair comparison remains the basis for the retention rule.

\section{Further MASt3R adapters}
\label{sec:further}

Table~\ref{tab:further} reports the three tests of the main text for the second control, for two other adapter ranks and for one mixture that the main text does not contain, beside the unmodified model and the main adapter. Its columns follow Table~\ref{tab:results}. We add the counts with the scale set outside the pictures, the 90th percentile of the scene errors and the correction gain on the 39 ordinary pairs. As in the main text, the correction gain is the coefficient that we obtain when we regress, pair by pair and with the main text's median scaling, the change that the second view makes to a model's inverse depth on the change that would be needed to reach the measured depth. We print three decimals where the main text rounds the same values to two. The main text's entries were rounded from these three-decimal values, so an interval end at a midpoint can differ by one unit in the last digit: the main text prints 1.00, 1.27 and 1.26 where this table has 1.005, 1.275 and 1.255. The second run of the second control and the rank-4 adapter were trained and evaluated on other GPUs with the same software versions. Before reading their results we recomputed the real-picture errors of the first main adapter on each of those machines, and they were identical to the local ones.

\begin{table*}[t]
\centering\footnotesize
\setlength{\tabcolsep}{3.5pt}
\begin{tabular}{@{}lccccccc@{}}
\toprule
 & Parallax gain & \multicolumn{2}{c}{Scenes above 0.10 / 0.05} & 90th percentile & \multicolumn{2}{c}{Error factor on ordinary pairs} & Correction \\
\cmidrule(lr){3-4}\cmidrule(lr){6-7}
Training & (200 entries) & one scale & scale outside & (one scale) & 39 pairs & 38 pairs & gain \\
\midrule
\tabinput tables/further_adapters.tex
\bottomrule
\end{tabular}
\caption{MASt3R adapters on the three tests of the main text. The gain is the median at $A=256$ with a 95\% interval over test entries. Scene counts are out of 83 real illusion scenes, under the main text's alignment with one scale per frame and with the scale set outside the picture. The 90th percentile is taken over the 83 scene errors. Error factors are medians of adapted-to-unmodified error ratios with 95\% intervals over scene groups, on the 39 ordinary pairs and on the 38 pairs of the offset-corrected set (the 27 ETH3D pairs and the 11 Middlebury pairs whose right image is shifted). The correction gain is the median over the 39 pairs. Every row below the first is one training run.}
\label{tab:further}
\end{table*}

\paragraph{The second control.}
In the control's consistent pairs the disparity is proportional to the frozen model's single-view inverse depth, so the target for the first view is that single-view output and the second view adds nothing to it. The second control repeats the control with one change. In each of these pairs we raise the normalised inverse depth to a power $p$ before scaling it to the pair's median disparity. We draw $p$ log-uniformly from $[0.5, 2]$ with a separate random generator, so every other random draw is the same as in the control. Near and far still follow the picture, while the amount of relief, flatter for $p<1$ and deeper for $p>1$, has to be read from the disparity. For $p$ away from 1 this amount differs from what the picture alone suggests, so the design removes the disagreement in ordering and keeps a disagreement in amount.

We wrote the design and its interpretation before the first run. The tail rule of the main text asks for at most 2 scenes above 0.10 and a 90th percentile of scene errors of at most half the unmodified model's. If the run met this rule, a target that needs the second view would remove the tail of large scene errors without any relief unrelated to the picture. If it met the main text's criterion for an unsuccessful transfer, which is that the tail rule fails and at least five scenes stay above 0.10, then needing the second view for the amount of relief is not enough to remove the tail in this mixture. Any other result was to be reported as inconclusive. The second run uses the seed of the control's second run, and we fixed before any result existed that a statement about this mixture requires the same interpretation in both runs.

Both runs meet this criterion. The tail rule fails on its scene count, with 6 scenes above 0.10 in each run where the rule allows 2, while the 90th percentiles of 0.052 and 0.060 are below half of the unmodified model's 0.130. Each run repairs 4 of the 10 failing scenes and breaks none, the six remaining scenes are the same in both runs, and the error is lower than the unmodified model's in all ten. Over the 52 groups, the failing groups go from 8 to 6 in each run, which the two-sided exact test does not separate from no change ($p=0.5$). The gain differs more between the runs than the scene counts do: it is 0.290 and 0.437 on the 200 entries, and 0.299 and 0.452 on the 192 distinct photographs. The error on ordinary pairs rises in 35 and 31 of the 39 pairs, although this mixture contains no stereogram.

The adapters learned the new target only in part. The training log holds the loss of every 50th update. Over the last tenth of training, the median logged loss on the pairs with a power is 0.052 in the first run and 0.051 in the second, against 0.019 in each control run of the same seed at the same updates (5 and 6 logged updates). Over the middle 80\% of training the values are 0.054 and 0.059 against 0.022 and 0.018 (64 and 59 logged updates). This control therefore only partly separates cue agreement from the need for a second view, and the interpretation above is limited to this mixture and these two runs.

\paragraph{Adapter rank.}
The main text's adapters have rank 8, except for the two runs of this paragraph, which the main text reports in one sentence. We trained the main mixture once at rank 4 and once at rank 16, with the seed and the data of the first main run. Only the rank changes, and with it the initial scale of the adapter, because its first matrix is initialised with a standard deviation of one over the rank. We fixed before these runs that the main text may say that the pattern holds at these ranks only if both runs have a gain interval that reaches 0.9 and at most 2 scenes above 0.10. Both intervals lie entirely above 0.9 and neither run has a scene above 0.10, so the condition, which concerns the gain and the real pictures, is met under any reading of its first part. Each run repairs all 10 failing scenes and breaks none. On ordinary pairs the two ranks also behave like rank 8, because the error rises in 35 and 33 of the 39 pairs, against 33 at rank 8, and both runs miss the retention rule. On the 11 Middlebury pairs after offset correction the factors are 0.711 [0.650, 0.837] and 0.703 [0.592, 0.889], close to the 0.715 [0.621, 0.850] at rank 8.

\paragraph{Real pairs with measured disparity.}
The adapter taught by the unmodified model takes the targets of its real pairs from the frozen model's own two-view output, so where that output follows the picture, the target does too. After seeing that adapter's result we fixed, before any training, the plan for a variant whose real-pair targets come from a measurement. It keeps that mixture and replaces the Flickr1024 pairs with pairs from the training split of InStereo2K \cite{bao2020instereo2k}, whose disparity maps come from a structured-light system. We use the 1,957 training pairs in five of the six parts of the release. The sixth part, a separate archive that lists 53 further pairs, was not unpacked, and we use none of the dataset's 50 test pairs.

The planned target set the depth to $1/d$ for a measured disparity $d$, which assumes that both views share one principal point. A check fixed with the plan tested this assumption on 16 training pairs before any training. For each pair we fit the unmodified model's two-view inverse depth against the measured disparity, $1/Z \approx a\,(d+c)$, we divide $c$ by the pair's median disparity, and we required the median of this signed ratio over the 16 pairs to lie within $\pm0.10$. The slopes were positive in all 16 pairs and every correlation was at least 0.91. The offsets, however, ran from $-14.0$ to $+8.5$ pixels at the 512-pixel input width and the median ratio was $-0.101$, so the check failed and, by its rule, that version was not trained.

We then redefined the target as $Z = 1/(d+c)$ with one offset $c$ per pair taken from the same fit, before any adapter had been trained on these pairs. The correspondence between the views still uses the measured disparity. One number per pair therefore comes from the unmodified model, and these data cannot tell whether it is an offset of the camera rig or an error of the model. For this reason we describe the target as measured disparity with an estimated offset and not as measured geometry. A pair keeps $c=0$ when the standard deviation of its disparity is below 5\% of its mean or when the absolute value of the fitted offset exceeds 0.75 of its median disparity. This happened for 262 of the 3,926 real items drawn during training, where an item is one draw and a pair can be drawn more than once. Two further conditions of the plan, a slope that is not positive and fewer than half of the measured pixels with $d+c$ of at least 1 pixel, never applied.

We evaluated this revised recipe with the measurements, rules and named outcomes that the plan had fixed for the first version, namely the gain, the tail rule on the real pictures and the retention rule on the 39 ordinary pairs. The recipe itself was fixed after the result of that check had been seen, so the result describes one run and is not a test fixed in advance. The adapter has a gain of 1.039 [1.029, 1.049] and removes the tail under the main text's alignment: all 10 failing scenes are repaired, none is broken, and no scene group stays above 0.10. With the scale set outside the pictures, 9 scenes stay above 0.10, against 7 for the main adapter. The error on the 39 ordinary pairs still rises by a factor of 1.579 [1.362, 1.817], in 34 of the 39 pairs, so the retention rule is not met, and among the outcomes that the plan had named this is the one in which the cost remains. The median correction gain rises from 0.40 to 0.67 (difference of the two medians 0.268, with an interval of [0.038, 0.370] over scene groups), and on the 11 Middlebury pairs after offset correction the factor is 0.767 [0.685, 0.880], while on the 27 ETH3D pairs it is 1.606 [1.337, 1.938]. The statement of the main text that no MASt3R adapter met both criteria therefore also holds for this adapter.

Table~\ref{tab:further} reports one training run of this recipe, whose target was defined after the numbers of that check for the 16 pairs had been seen. An earlier training of the same recipe ran under another PyTorch version by mistake. We keep that run out of the table, and its results lead to the same outcome, with a gain of 1.036 [1.027, 1.054], no scene above 0.10 and an ordinary-pair factor of 1.572 [1.217, 1.852].

\section{Camera side}

Table~\ref{tab:mirror} reports gains and scene counts on inputs mirrored left to right. For Middlebury 2001 \cite{scharstein2002taxonomy} we evaluate six scenes with both reference views. The calibration of these pairs is not given, so we fit the measured disparity by least squares on the predicted inverse depth of the reference view and report the median absolute residual in source pixels. With the left image first, the three one-sided MASt3R adapters have residuals below 0.6 pixels in all six scenes, but with the right image first, one, two and one scenes, respectively, have residuals between 1.7 and 4.6 pixels. Both runs trained on mirrored and original inputs stay below 0.6 pixels in both orders.

\begin{table}[t]
\centering\footnotesize
\setlength{\tabcolsep}{3pt}
\begin{tabular}{@{}lrrrrc@{}}
\toprule
 & \multicolumn{4}{c}{Median gain at $A$ (px)} & Scenes above \\
\cmidrule(lr){2-5}
Model or adapter & 16 & 64 & 128 & 256 & 0.10 / 0.05 \\
\midrule
\tabinput tables/mirror_table.tex
\bottomrule
\end{tabular}
\caption{Mirrored inputs. The gain uses original photograph content and 200 stereograms, and the failure counts use the 83 real scenes and the original scale alignment.}
\label{tab:mirror}
\end{table}

\paragraph{Training with shuffled photographs.}
We repeat the main MASt3R training mixture and permute the photo blocks only in the stereogram pairs. The disparity fields and training schedule match the original mixture, and we apply the same target construction to the shuffled photos, including estimating rays from the first view. On 192 distinct test photographs, the modified mixture gives a median gain of 0.962 [0.931, 0.984], and the median paired difference from the original mixture is -0.048 [-0.077, -0.029]. On real pictures of depth, 2 of the 83 scenes have errors above 0.10 and the 90th percentile is 0.039, while with the scale set outside the pictures 10 scenes exceed 0.10. Across 39 ordinary pairs, the ratio to unmodified MASt3R is 1.44 [1.13, 1.97]. We trained this version once, and shuffling also changes block boundaries and can change the rays estimated from the first view. This mixture can raise the gain even when its stereogram component has no coherent photographic scene, and the difference in gain meets the preset equivalence margin of 0.10.

\section{When the picture occupies part of the image}

The stereograms of the main text fill the whole frame. Here we place the photograph in a central rectangle that occupies 25\%, 50\%, 75\% or 100\% of the frame, and the surrounding area contains shuffled blocks from the same photograph. The evaluation region is the central 40\% of the width and of the height, without the columns that the second view no longer shows. It lies inside the smallest picture, so it covers the same pixels at every picture size. We use the same relief across picture sizes, at $A=256$, and a separate slanted plane at $A=128$. We compare each of the 200 test entries with itself and resample entries for the original 95\% intervals. Before reading the central measurements, we check that the full-frame gain matches the original over the original evaluation region. Table~\ref{tab:inset} reports the paired effects, and Table~\ref{tab:inset-size} compares the gains for each picture area with the full-frame gain from the original region.

Five of the seven models have intervals entirely within the tolerance of 0.10 in either direction that we fixed in advance, and the other two are uncertain. This result supports a small effect of picture area for those five models in the tested context, and restricting the comparison to the 192 distinct test photographs absent from training leaves the model-level classifications unchanged.

\begin{table}[t]
\centering\footnotesize
\setlength{\tabcolsep}{3pt}
\begin{tabular}{@{}lcc@{}}
\toprule
Model & All entries & Distinct photographs \\
\midrule
DUSt3R & 0.028 [-0.009, 0.058] & 0.027 [-0.009, 0.055] \\
 & \textit{Within margin} & \textit{Within margin} \\
MASt3R & 0.128 [0.084, 0.177] & 0.122 [0.069, 0.175] \\
 & \textit{Uncertain} & \textit{Uncertain} \\
VGGT & -0.004 [-0.013, 0.010] & -0.005 [-0.013, 0.011] \\
 & \textit{Within margin} & \textit{Within margin} \\
Depth Anything 3 & 0.065 [0.040, 0.117] & 0.065 [0.039, 0.116] \\
 & \textit{Uncertain} & \textit{Uncertain} \\
Pi3X & 0.029 [0.014, 0.043] & 0.030 [0.014, 0.045] \\
 & \textit{Within margin} & \textit{Within margin} \\
MapAnything & -0.010 [-0.037, 0.014] & -0.013 [-0.043, 0.015] \\
 & \textit{Within margin} & \textit{Within margin} \\
VGGT-$\Omega$ & 0.009 [-0.013, 0.020] & 0.009 [-0.013, 0.020] \\
 & \textit{Within margin} & \textit{Within margin} \\
\bottomrule
\end{tabular}
\caption{Median paired change and 95\% interval from 100\% to 25\% picture area. The margin is 0.10 in either direction. We compare the original 200 entries with the 192 distinct test photographs absent from training.}
\label{tab:inset}
\end{table}

\begin{table}[t]
\centering\footnotesize
\setlength{\tabcolsep}{3pt}
\begin{tabular}{@{}lrrrrr@{}}
\toprule
Model & 25\% & 50\% & 75\% & 100\% & Original \\
\midrule
DUSt3R & 0.205 & 0.247 & 0.277 & 0.137 & 0.156 \\
MASt3R & 0.376 & 0.441 & 0.331 & 0.091 & 0.111 \\
VGGT & 0.007 & 0.006 & 0.010 & 0.007 & 0.010 \\
Depth Anything 3 & 0.185 & 0.198 & 0.160 & 0.051 & 0.077 \\
Pi3X & 0.032 & 0.028 & 0.013 & 0.007 & 0.012 \\
MapAnything & 0.081 & 0.071 & 0.079 & 0.070 & 0.110 \\
VGGT-$\Omega$ & 0.029 & 0.015 & 0.011 & 0.013 & 0.014 \\
\midrule
Main MASt3R & 1.092 & 1.102 & 1.100 & 1.014 & -- \\
Two-sided MASt3R & 1.159 & 1.154 & 1.149 & 1.070 & -- \\
Two-sided VGGT & 1.039 & 1.018 & 1.020 & 1.011 & -- \\
\bottomrule
\end{tabular}
\caption{Median relief gain in the central region at each picture area. The last column is the gain of the full-frame stimulus recomputed in this run over the original evaluation region. It reproduces the saved gain of every entry for six models. For MapAnything, whose output is not identical between runs, the recomputed median is 0.110 against the saved 0.109. Rows below the rule show the three adapters for comparison.}
\label{tab:inset-size}
\end{table}

For the plane stimulus, we call the prediction flat when the upper 95\% limit for median flat error is below 0.02, and Table~\ref{tab:inset-plane} reports how closely the central depth follows a plane. Table~\ref{tab:inset-surround-plane} compares it with a plane fitted outside the rectangle, which exists only for the 25\% and 50\% pictures. For that comparison we fit an affine function to the inverse depth in the surround, take the median absolute deviation of the central inverse depth from it and divide by the median inverse depth of the surround, and the single-view value comes from the model's single-view output for the first view, for which DUSt3R, MASt3R and the MASt3R adapters receive the first view twice. In all these stimuli the relief or plane extends through the picture and the surround, so a picture mounted on a wall at a different depth is outside the scope of this test.

\begin{table}[t]
\centering\footnotesize
\setlength{\tabcolsep}{3pt}
\begin{tabular}{@{}lcc@{}}
\toprule
Model & 25\% [95\% interval] & 50\% [95\% interval] \\
\midrule
DUSt3R & 0.002 [0.002, 0.002]\,$^*$ & 0.003 [0.003, 0.004]\,$^*$ \\
MASt3R & 0.003 [0.003, 0.003]\,$^*$ & 0.004 [0.003, 0.004]\,$^*$ \\
VGGT & 0.001 [0.001, 0.001]\,$^*$ & 0.001 [0.001, 0.002]\,$^*$ \\
Depth Anything 3 & 0.005 [0.005, 0.006]\,$^*$ & 0.006 [0.005, 0.007]\,$^*$ \\
Pi3X & 0.002 [0.002, 0.002]\,$^*$ & 0.003 [0.003, 0.004]\,$^*$ \\
MapAnything & 0.007 [0.006, 0.009]\,$^*$ & 0.012 [0.010, 0.015]\,$^*$ \\
VGGT-$\Omega$ & 0.014 [0.010, 0.016]\,$^*$ & 0.019 [0.015, 0.027] \\
\midrule
Main MASt3R & 0.003 [0.003, 0.003] & 0.003 [0.003, 0.003] \\
Two-sided MASt3R & 0.003 [0.003, 0.004] & 0.003 [0.003, 0.004] \\
Two-sided VGGT & 0.005 [0.005, 0.006] & 0.006 [0.005, 0.006] \\
\bottomrule
\end{tabular}
\caption{Median flat error from paired views. Asterisks mark an upper interval bound below 0.02 for the original models. The adapter rows are descriptive.}
\label{tab:inset-plane}
\end{table}

\begin{table}[t]
\centering\footnotesize
\setlength{\tabcolsep}{3pt}
\begin{tabular}{@{}lcc@{}}
\toprule
Model & 25\%, pair / single & 50\%, pair / single \\
\midrule
DUSt3R & 0.006 / 0.001 & 0.009 / 0.006 \\
MASt3R & 0.009 / 0.010 & 0.014 / 0.052 \\
VGGT & 0.003 / 0.003 & 0.007 / 0.006 \\
Depth Anything 3 & 0.015 / 0.021 & 0.021 / 0.045 \\
Pi3X & 0.005 / 0.003 & 0.013 / 0.020 \\
MapAnything & 0.022 / 0.019 & 0.041 / 0.041 \\
VGGT-$\Omega$ & 0.037 / 0.050 & 0.069 / 0.097 \\
\midrule
Main MASt3R & 0.007 / 0.012 & 0.009 / 0.062 \\
Two-sided MASt3R & 0.009 / 0.012 & 0.011 / 0.061 \\
Two-sided VGGT & 0.013 / 0.005 & 0.014 / 0.015 \\
\bottomrule
\end{tabular}
\caption{Median central error relative to the plane fitted to the surrounding region. Each cell gives the two-view and single-view errors.}
\label{tab:inset-surround-plane}
\end{table}

\section{Parallax gain and large errors on real pictures of depth}

Table~\ref{tab:seven-real} compares the full-frame stereogram gain with failure counts in the real illusion dataset. For the four models added to this evaluation (Depth Anything 3, Pi3X, MapAnything and VGGT-$\Omega$), we resize the 4:3 crop to $1024\times768$ before loading it. We check the same resize for the three original models, under the rule that we retain the original results for all three if any median scene difference reaches 0.005 or if the set of failures changes for any model. We run the resized evaluation for DUSt3R and Depth Anything 3 on an RTX 2070 Super, and across 10 frames checked on both GPUs the largest absolute difference in median relative error is 0.00126.

The resized inputs change the result beyond the preset limits for MASt3R. Table~\ref{tab:seven-real} therefore uses the original results for MASt3R, DUSt3R and VGGT, and Table~\ref{tab:seven-gate} reports both results for all three checks.

Large failures on these scenes also occur outside the DUSt3R lineage. The rank correlation between gain and failure count is 0.85 across these seven checkpoints, but this value describes the selected checkpoints, several of which share a lineage.

\begin{table}[t]
\centering\footnotesize
\setlength{\tabcolsep}{3pt}
\begin{tabular}{@{}lccc@{}}
\toprule
Model & Gain & Failed scenes & Failed groups \\
\midrule
DUSt3R & 0.16 & 6/83 & 6/52 \\
MASt3R & 0.11 & 10/83 & 8/52 \\
VGGT & 0.01 & 1/83 & 1/52 \\
Depth Anything 3 & 0.08 & 2/83 & 2/52 \\
Pi3X & 0.01 & 0/83 & 0/52 \\
MapAnything & 0.11 & 5/83 & 5/52 \\
VGGT-$\Omega$ & 0.01 & 0/83 & 0/52 \\
\bottomrule
\end{tabular}
\caption{Large errors exceed 0.10 inside the picture region, a threshold that we selected for MASt3R. Gains are from the largest disparity setting of the original full-frame stereograms.}
\label{tab:seven-real}
\end{table}

\begin{table}[t]
\centering\footnotesize
\setlength{\tabcolsep}{3pt}
\begin{tabular}{@{}lcc@{}}
\toprule
Model & Median difference & Original / resized failures \\
\midrule
MASt3R & 0.0004 & 10 / 11 \\
DUSt3R & 0.0002 & 6 / 6 \\
VGGT & 0.0003 & 1 / 1 \\
\bottomrule
\end{tabular}
\caption{The resize check compares the median absolute difference in error over scenes and the number of scenes with errors above 0.10. The set of failing scenes changes for MASt3R and is the same for DUSt3R and VGGT.}
\label{tab:seven-gate}
\end{table}

\section{Two views from the Robust MVD ETH3D split}

The ETH3D split of Robust MVD contains 104 samples from 13 sequences \cite{schroeppel2022robust}. Each sample has a key view and multiple source views, of which we use the key view and the nearest source view by index in the sample list. We centre crop both images to 4:3 and resize them to $1024\times768$ pixels, and the models receive images alone. For evaluation we align the predicted depth by the ratio of medians on valid pixels, clip it to 0.1--100 metres and compute the mean absolute relative error and the inlier ratio at 1.03. The comparison therefore differs from the benchmark's published runs in its view selection, image support and input modalities. Six sites also appear in our rectified-pair test (delivery area, electro, facade, playground, terrace and terrains), so the two comparisons share some scenes.

For each model and adapter we take the median of the paired two-view relative-error ratios, with a 95\% interval that resamples the 13 scenes with replacement. The rule fixed in advance labels an adapter as having a cost when the lower end of this interval is above 1.05 and as having no cost when the upper end is at most 1.05, and it makes no statement otherwise. A ratio comparison needs at least 100 valid paired cases, which every comparison under this rule has. The one-view and inlier results are descriptive.

Table~\ref{tab:mvd-base} reports the seven original models, and Table~\ref{tab:mvd} reports the paired comparisons, including the ratios of the main adapters' errors to their matching controls. The first main MASt3R adapter has a median error ratio of 1.67 [1.39, 2.15], and across the complete adapter comparisons the medians range from 1.03 to 3.00. With only the key view, which MASt3R receives twice, the paired error ratio for the first main adapter is, by contrast, 1.020 [0.999, 1.035].

By the rule above all three main MASt3R runs have a cost on this two-view benchmark, with lower interval ends of 1.39, 1.39 and 1.44. The condition fixed in advance for stating the cost here, which asked for the first run and at least one other run, is therefore met.

After seeing the results, we set aside the six sites shared with the rectified test, and we use the remaining subset to describe the effect of site overlap. On the remaining 56 samples from seven sites, the ratios for the three main runs are 1.79 [1.56, 2.29], 1.94 [1.72, 2.60] and 1.72 [1.51, 2.13], with intervals that resample the seven sites. This subset has fewer than the 100 cases that the rule needs, so the rule does not apply to it and these ratios only describe it. Our first computation set aside five of the six sites and kept terrains, and on its 64 samples from eight sites, which the rule does not cover either, the ratios were 1.67 [1.37, 2.19], 1.83 [1.31, 2.29] and 1.59 [1.37, 2.05].

\begin{table}[t]
\centering\footnotesize
\setlength{\tabcolsep}{3pt}
\begin{tabular}{@{}lccc@{}}
\toprule
Model & Rel. error (\%) & Inliers (\%) & Valid inputs \\
\midrule
DUSt3R & 3.63 & 68.5 & 104 \\
MASt3R & 2.94 & 73.9 & 104 \\
VGGT & 2.61 & 75.5 & 104 \\
Depth Anything 3 & 2.92 & 74.8 & 104 \\
Pi3X & 2.00 & 82.4 & 104 \\
MapAnything & 3.48 & 66.9 & 104 \\
VGGT-$\Omega$ & 2.49 & 74.9 & 104 \\
\bottomrule
\end{tabular}
\caption{Mean absolute relative error and proportion of estimated depths within a factor of 1.03 on the two-view inputs. Both are computed over the valid pixels of each input and then averaged over the inputs.}
\label{tab:mvd-base}
\end{table}

\begin{table}[t]
\centering\footnotesize
\setlength{\tabcolsep}{3pt}
\begin{tabular}{@{}lcc@{}}
\toprule
Adapter & Paired $n$ & Ratio [95\% interval] \\
\midrule
Main MASt3R, run 1 & 104 & 1.668 [1.386, 2.153] \\
Main MASt3R, run 2 & 104 & 1.838 [1.391, 2.163] \\
Main MASt3R, run 3 & 104 & 1.619 [1.444, 2.041] \\
MASt3R control, run 1 & 104 & 1.146 [1.092, 1.232] \\
MASt3R control, run 2 & 104 & 1.103 [1.049, 1.219] \\
Two-sided MASt3R, run 1 & 104 & 2.614 [2.054, 3.111] \\
Two-sided MASt3R, run 2 & 104 & 2.998 [1.932, 3.446] \\
Stereograms and duplicated views & 104 & 2.523 [1.838, 3.180] \\
MASt3R with real training pairs & 104 & 1.028 [0.992, 1.060] \\
Main DUSt3R, run 1 & 104 & 1.322 [1.198, 1.614] \\
Main DUSt3R, run 2 & 104 & 1.426 [1.265, 1.917] \\
DUSt3R control & 104 & 1.098 [1.053, 1.133] \\
Two-sided VGGT & 104 & 2.301 [1.868, 2.984] \\
\midrule
Main DUSt3R over control & 104 & 1.292 [1.097, 1.450] \\
Main MASt3R over control & 104 & 1.373 [1.168, 1.660] \\
\bottomrule
\end{tabular}
\caption{The upper rows compare each adapter with its unmodified checkpoint on the same two-view inputs, and the last two rows compare the main adapter with its control. Intervals resample scenes, and a ratio above 1 means higher error for the adapted model.}
\label{tab:mvd}
\end{table}

\section{Variation in gain across photographs}

Table~\ref{tab:gain-spread} reports how many photographs have negative or relatively large gains, because the medians in the main text describe the typical response and individual photographs can produce a different response.

\begin{table}[t]
\centering\footnotesize
\setlength{\tabcolsep}{3pt}
\begin{tabular}{@{}lrr@{}}
\toprule
Model & Gain below 0 & Gain above 0.5 \\
\midrule
DUSt3R & 50 & 38 \\
MASt3R & 62 & 48 \\
VGGT & 67 & 3 \\
Depth Anything 3 & 61 & 7 \\
Pi3X & 72 & 4 \\
MapAnything & 55 & 26 \\
VGGT-$\Omega$ & 80 & 9 \\
\bottomrule
\end{tabular}
\caption{Counts over the original 200 natural-image test entries at $A=256$ for each unmodified checkpoint.}
\label{tab:gain-spread}
\end{table}

\section{Fit and matching diagnostics for MASt3R}

This section reports how well the gain regression fits and how accurate the descriptor matches are before and after adaptation. We recompute gains at $A=256$ for unmodified MASt3R and its first main adapter, and both versions reproduce the saved gains in the 200-entry test within the preset limits, a median absolute difference below 0.005 and a 95th percentile below 0.02. We report medians over the 192 distinct photographs absent from adapter training. The median coefficient of determination $R^2$ of the gain regression is 0.956 before adaptation and 0.996 after it. The median squared correlation between its two predictors is 0.145 before and 0.148 after adaptation, and the 95th percentiles of this squared correlation are 0.648 and 0.635. The archived median horizontal match errors are 0.418 and 0.390 pixels, with a median paired change of -0.023 [-0.040, -0.006] pixels. The returned matches cover 1.6\% and 1.6\% of model pixels in the regression region. The matching algorithm starts from an eight-pixel sampling stride, and these errors describe the matches it returns.

\end{document}